\documentclass[conference]{IEEEtran}
\usepackage{times}
\usepackage[numbers,sort&compress]{natbib}
\usepackage{multicol}
\usepackage{amsmath,amssymb,booktabs,graphicx}
\usepackage{tikz}
\usetikzlibrary{arrows.meta,positioning,fit,backgrounds}
\usepackage{xcolor}
\usepackage[bookmarks=true,hidelinks]{hyperref}
\hypersetup{pdfauthor={Anonymous},pdftitle={Patch, Don't Retrain: Can LLM Agents Program the Weights of a Complex Robot Policy?}}

\begin{document}
\title{Patch, Don't Retrain: Can LLM Agents Program the Weights of a Complex Robot Policy?}
\author{Denis Koterov, Anukriti Singh, Kasra Torshizi, Pratap Tokekar}
\maketitle
\begin{abstract}
Autoresearch agents built on large language models (LLMs) improve software by proposing, testing, and merging changes to code. Recent work suggests that LLMs can also read and write neural network weights directly. We ask whether this \emph{weight-space programming} extends to end-to-end robotics policies, such as Vision-Language-Action (VLA) models, where the effect of a weight change is visible through trajectories executed in a closed loop. Here, an agent must infer what happens inside the model and attribute behavioral effects to specific weight changes. We task LLM agents with directly editing the weights of a trained SmolVLA policy without gradients, using Git-style patches to track edits, independent checker agents to test claims from parallel sub-agents, and persistent memory to record what the agents learn. In a simulated grasping task, the system diagnosed and corrected the misplacement of the SO-101 robot arm’s base and two other numerical training setup errors, metrically changing the VLA model's action outputs by directly editing its weights. These edits subsequently raised the held-out success from 15/60 to 49/60 episodes while reducing action jitter about fourfold; in a small exploratory hardware trial, its calibration edits produced grasps where the unedited policy missed. However, in further experiments, it failed on tasks aiming to make the policy reach for a cube outside its trained workspace or grasp a cup by its handle. We hypothesize that weight-space programming of a VLA succeeds when the required information is already present in the network. 
\end{abstract}
\IEEEpeerreviewmaketitle

\section{Introduction}
Recent work on ``autoresearch'' shows that agents based on frontier Large Language Models (LLMs) can propose experiments, run them, and use the results to decide what to experiment next~\cite{lu2024aiscientist,karpathy2026autoresearch,novikov2025alphaevolve}. The artifact that is typically evolved through autoresearch is usually code: an agent forms a hypothesis, implements it in a program, runs the experiment, and keeps the changes in the code only if they improve a target metric. Separate copies of the code let the agent test several hypotheses in parallel. Recent work suggests that the artifact need not be code: agents can also reason about, read and write the weights of a neural network~\cite{takehi2026weightspace}. This is referred to as \emph{weight-space programming}. The initial weight-space programming results are promising. We ask whether an agent can improve a vision-language-action policy~\cite{brohan2023rt2,kim2024openvla,black2024pi0,shukor2025smolvla} over successive rounds of editing, using the robot’s behavior to guide each new edit. 

Unlike language models, for VLA robot policies, the effects of weight edits are visible only through the trajectory. For instance, say the robot gripper turns toward the wrong face of a block. Did the policy misread the block’s orientation (failure in perception), or did it see the orientation correctly but turn the wrist too little (failure in action)? The agent has to work out what went wrong, decide which weights to change, and see what the robot does on its next attempt. Given the model’s size, the task's complexity, and the multi-modality, the effectiveness of directly editing weights  remains an open question and drives our curiosity in this paper.

\begin{figure}[t]
  \centering
  \includegraphics[width=\columnwidth,trim=0 298 0 0,clip]{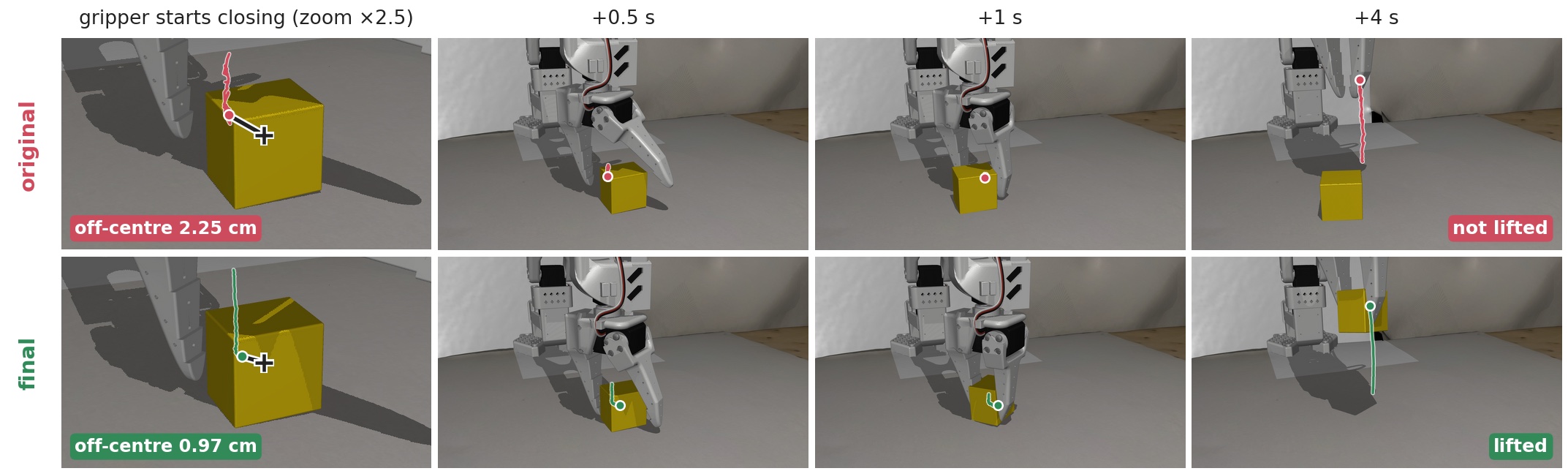}\par
  \vspace{2pt}
  \begingroup
    \definecolor{teaserink}{HTML}{254D5A}
    \definecolor{teasergreen}{HTML}{246345}
    \setlength{\fboxrule}{0.55pt}
    \setlength{\fboxsep}{4pt}
    \noindent\makebox[\columnwidth][l]{%
      \makebox[.03357\columnwidth][c]{%
        \rotatebox[origin=c]{90}{\color{teaserink}\sffamily\bfseries
          \fontsize{4.1}{5}\selectfont Agent}}%
      \hspace{.00559\columnwidth}%
      \fcolorbox{teaserink!70}{white}{%
        \begin{minipage}{\dimexpr.95711\columnwidth-2\fboxsep-2\fboxrule\relax}
          \sffamily\fontsize{8}{10}\selectfont
          \noindent Diagnose failure\hfill$\rightarrow$\hfill
          Trace cause\hfill$\rightarrow$\hfill Edit weights\par
          \vspace{3pt}
          {\setlength{\fboxsep}{3pt}%
           \noindent\colorbox{teasergreen!8}{%
             \begin{minipage}{\dimexpr\linewidth-2\fboxsep\relax}
               \raggedright\fontsize{7.5}{9}\selectfont
               \textcolor{teasergreen}{\bfseries Example patch}\enspace
               Ignore 26 padded action channels\par
               \vspace{1pt}
               \textcolor{teasergreen}{\ttfamily
                 \detokenize{W["action_in_proj"][:, 6:32] = 0}}
             \end{minipage}}\par}
          \vspace{3pt}
          {\centering\fontsize{7.5}{9}\selectfont
           Ten edits changed 0.5\% of the weights without backpropagation.\par}
        \end{minipage}}}\par
  \endgroup
  \vspace{2pt}
  \includegraphics[width=\columnwidth,trim=0 0 0 346,clip]{images/teaser_p34.jpg}
  \caption{The original policy closes 2.25\,cm off-center and pushes the block away (top).
    On the same placement, the final policy closes 0.97\,cm off-center and lifts the block (bottom).
    The center panel shows one of the ten edits between the two policies.}
  \label{fig:teaser}
\end{figure}

\begin{figure}[t]
\centering
\includegraphics[width=0.95\columnwidth]{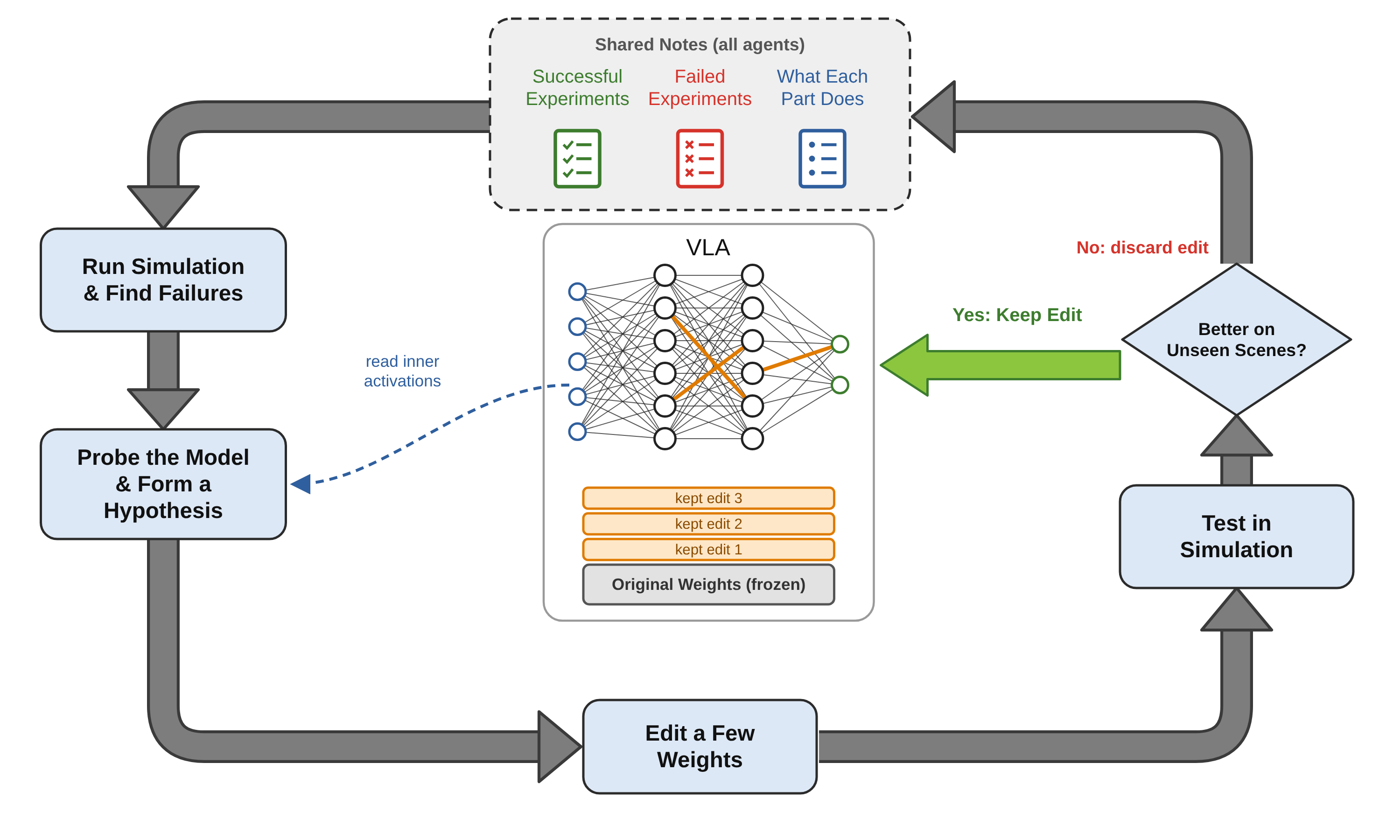}
\caption{The top panel shows the weight-space editing loop. Agents diagnose failures in simulation, probe the policy to form hypotheses, and test targeted weight edits in closed-loop rollouts. They retain edits that improve performance on unseen scenes and record both successful and failed experiments in shared memory. 
}
\label{fig:method}
\end{figure}

To study this, we gave a frontier agent (Claude Opus 5.5) a trained VLA model, access to a simulator in which to run experiments, and tools to inspect and edit the VLA model weights. We force the agent to \emph{not} using any gradients/backpropagation, so only weight space programming is at play. The agent was prompted to investigate a specific failure, propose a weight change ``patch'', and test if the patch improved the failure. The ``patches" are kept ``git style"\footnote{Although without the ability to merge two branches together as merging weights is not defined.}: each builds on a parent and can be extended with new changes. Within this setup, sub-agents can develop several branches in parallel, independent checker agents re-examine every claimed improvement, and patches that pass review are promoted to the mainline (Fig.~\ref{fig:method}). The framework also lets agents keep a persistent record of every hypothesis they propose and what they learn about the model’s structure. Each patch edits only the policy’s weights, preserves its architecture, and can be inspected and reverted (Fig.~\ref{fig:teaser}).

Our goal in this paper is to understand what can frontier model based agents achieve with weight space programming for VLA models. Our preliminary work uses a SmolVLA policy for a block grasping task to investigate four questions about the agent’s weight-space edits.
\begin{itemize}
\item \textbf{Q1: Does weight-space programming work for VLAs?} Our preliminary results show that the agent repaired three grasping failures (held-out success 15/60 $\rightarrow$ 49/60). This is encouraging and motivates several additional experiments to investigate how effective weight-space programming can be for VLAs in Stage 2. 
\item \textbf{Q2: How does the agent attribute cause and effect?} Our preliminary study finds that the agent starts with offline checks (inspecting weights, probing and intervening on internal features, replaying stored episodes), then tests promising edits in short closed-loop rollouts before full evaluation (Sec.~\ref{sec:skills}). In Stage 2, we plan to implement a vector-searchable tree database of the learned model map to better understand agents' knowledge clustering and exploration patterns. 
\item \textbf{Q3: What can it not do?} We recognize that improving a VLA model with no gradient-based updates has its limits. What are those limits? In our preliminary experiments, we find that the agent could not make the policy reach outside its workspace or do behaviors that were never in its demonstrations (e.g., grasp a cup by its handle). Edits seem to repair skills the policy partly has, not add new ones. In stage 2, we plan to expand this failure testing into more action rich tasks to see if a more learned environment can mean better generalization for LLM-weight-programs. 
\end{itemize}

The study is exploratory: it establishes feasibility on one checkpoint and one task family, and motivates further experiments in Section~\ref{sec:plan}.

\section{Related Work}
\textbf{Autoresearch and self-improvement.} LLM agents automate research from ideas to papers \citep{lu2024aiscientist}, tune training code \citep{karpathy2026autoresearch}, evolve algorithms \citep{novikov2025alphaevolve}, and recursively improve their own code \citep{zhang2025dgm}. In all of these, the object being improved is code or text; \citet{takehi2026weightspace} report that LLMs can also read and write network weights. We study this where the model is a robot policy and the evidence about an edit is closed-loop behavior.

\textbf{VLA adaptation.} VLAs \citep{brohan2023rt2,kim2024openvla,black2024pi0,shukor2025smolvla} remain sensitive to changes in camera pose, background, and lighting \citep{pumacay2024colosseum}. They are usually adapted by fine-tuning \citep{hu2022lora,kim2025oft} or corrected by residual policies that add a learned correction to the policy's actions. Our edits instead change existing weights and add no modules. We do not assume editing is cheaper than fine-tuning; that requires an explicit comparison.

\textbf{Interpretability and editing.} Probes show where information is decodable \citep{alain2016probes}, but decodable information is not necessarily used \citep{hewitt2019control}; interventions test whether it is \citep{geiger2021causal}. Such interventions can locate and edit facts in language models \citep{meng2022rome}, and \citet{haon2025steering} steer VLAs by modifying activations at inference time. \citet{ahmed2026mind} decompose policy activations with a sparse autoencoder and label the resulting features by the robot's kinematic state to diagnose failures. Here the agent performs the analysis, and its edits are persistent weight changes whose effect depends on subsequent observations.

\section{The Weights Edit Loop }
\label{sec:agent}
Agents form hypotheses about how the current weights produce behavior, edit the weights, run experiments, analyze the results, and repeat. Every agent used Claude Opus~5.5 running in T3 Code.

\textbf{Objective and constraints.} The agent targets an undesirable behavior: either a failure mode, such as closing on the wrong pair of the block's faces, or a degradation that need not fail the task, such as jittery commands. It measures the behavior with a scalar computed from task variables along each trajectory, such as the block's offset from the gripper. An edit changes weights but not the architecture, and is accepted only if it reduces this measure, raises task success on the target placements, and lowers success on behavior to be preserved by no more than a tolerance fixed in advance; the tolerance absorbs the noise of success rates estimated from finite rollouts. Because each quantity is measurable only through rollouts, the agent does not optimize it directly: it builds edits from hypotheses about the model and uses these conditions as acceptance tests.

\subsection{Agent Structure}
\textbf{Roles and loops.} A human sets the task and its success criteria, supplies the held-out placements, and occasionally constrains the approach (e.g., ruling out open-loop gain changes); the human never selects designs or edits. A \emph{lead agent} works in rounds: it studies the remaining failures of the current best policy and launches \emph{sub-agents} in parallel with written briefs. In the inner loop, each \emph{builder} sub-agent forms a hypothesis, probes the model, writes a patch, and tests it on the inexpensive rungs (i)--(v) of the test ladder (Sec.~\ref{sec:skills}). In the middle loop, claimed improvements go to a fresh \emph{checker} agent that receives the patch, its evidence, and the builder's claim, and is instructed to refute it on placements the builder did not use; it returns confirmed, partial, or refuted. In the outer loop, the lead evaluates surviving candidates, runs each promotion candidate once on held-out placements, and \emph{promotes} the best: the mainline moves to that chain of patches, whose weights become the starting point of the next round. Fig.~\ref{fig:checker} follows one correction through these roles.

\textbf{Git-style patches.} Each patch is a short program that names its parent and changes the parent's weights; its docstring must state the hypothesis, evidence, expected effect, and why nothing else should change. Patches form a tree that branches but can never merge; an idea needed on another branch is re-implemented there. The original weights are read-only, every variant is rebuilt from them by replaying its chain, and each patch declares the units it modifies so that conflicting chains are refused.

\textbf{Persistent memory.} A run involves far more experiments than fit in one agent's context. Agents therefore append every experiment, positive or negative, to an \emph{experiment log} with its evidence, and record what they learn about the network in a \emph{model map}\footnote{Both are distinct markdown files with a certain textual structure}: which interfaces are unsupervised, where task variables are decodable, and which units are in use. Agents read both before proposing patches.

\textbf{Rules.} Patches may not use gradient-based training or new demonstrations, and may not replace the network's computation with explicit conditional logic, which agents tended to write in earlier unstructured attempts. State-dependent edits (below) are allowed because they reuse the network's own units and features, are derived from measurements, and leave the network computing the action. Agents started from a library of 30 editing strategies distilled from an earlier run; they have the ability to add strategies but mostly worked within the library.

\subsection{Agent skills}
\label{sec:skills}

\textbf{Edits.} The promoted patches fell into three families, all of which change existing weights and leave the architecture intact.

\paragraph{Structural} These edits set an identifiable subset of weights exactly, with no fitting, such as zeroing the 26 input columns of the action input projection that read unsupervised padding noise (Sec.~\ref{sec:pad}).

\paragraph{Routing} These edits carry a feature the model already computes to where it can be read downstream. In an attention value projection, the rank-one update $W_v' = W_v + u\,(r' - W_v^\top u)^\top$ with $\|u\|=1$ gives $u^\top W_v' h = r'^\top h$: the readout $r'$ replaces what $W_v$ previously wrote along $u$. The agent used this to carry the face pair from the vision-language model into directions of the action expert that carry little signal on recorded episodes, where the face pair had been only weakly decodable.

\paragraph{State-dependent} These edits rewrite a few rarely active feed-forward units so that each applies a correction only in a chosen state. Each unit adds $\Delta y_i = d_i\,\mathrm{silu}(g_i^\top x)\,(u_i^\top x)$: the gate row $g_i$ sets \emph{when} it acts (e.g., while the gripper closes) and keeps it silent elsewhere, the up row $u_i$ reads \emph{how much} to correct (e.g., the gap between the target and the current plan), and the down column $d_i$ sets \emph{where} the correction is written (e.g., wrist roll). Because the readouts are fitted to recorded activations, these edits, unlike structural ones, are not exact.

\textbf{Test ladder.} Closed-loop episodes are the only reliable evidence but cost minutes each, so agents climb a ladder of increasingly expensive elimination tests to throw out the bad ideas quickly: (i) analysis of stored trajectories; (ii) policy-free physics replays that re-simulate stored episodes with a modified action or object state to bound what a fix could gain; (iii) \emph{linear probes} \citep{alain2016probes}, classifiers that predict a task variable from one layer's features, whose \emph{probe accuracy} on unseen scenes shows where the variable is decodable; (iv) \emph{interventions} \citep{geiger2021causal}, which alter a feature for a single action chunk with the noise held fixed and measure how much the action changes, to test whether the policy uses that feature; (v) short closed-loop rollouts paired against the parent; and (vi) full evaluation suites.

\textbf{Held-out discipline.} Sub-agents used one set of object placements to tune and select patches. The lead tested each patch up for promotion once on a second set of placements that the sub-agents could not see. The lead reused this second set across rounds and used its scores to decide which branch to develop next. 

\section{What the Agent Did: A Preliminary Study}
\label{sec:prelim}
\textbf{Setup.} The agent was given a 450M-parameter SmolVLA checkpoint fine-tuned for 6k steps on 20 demonstrations of picking up a yellow block in MuJoCo \citep{todorov2012mujoco}, with the vision-language backbone frozen.
SmolVLA encodes camera images with a SigLIP vision encoder \citep{zhai2023siglip}, passes the image tokens through a connector into a language model, and an action expert attends to these features to generate 50-action chunks with ten flow-matching steps \citep{lipman2023flow}. We asked the agent to reduce jitter, perform well without rendered shadows, and align the gripper before closing, without reducing success (lifting the block 5\,cm and holding it for 1\,s). Metrics were fixed before the first edit. Jitter is the mean absolute second difference of the executed (clipped) joint commands,
$\frac{1}{6(T-2)}\sum_{t,j}\left|a_{t+1,j} - 2a_{t,j} + a_{t-1,j}\right|$, over all six joints including the gripper and the full 18\,s episode at 30\,Hz. \emph{Selection} placements are the 20 training placements (shadows on and off) and 40 fresh random placements that do not appear in the training data (shadows off); agents may use both to choose edits. \emph{Held-out placements} are 30 other placements from the dataset's evaluation set, run with shadows on and off, that are never used for choosing and are evaluated once per promotion candidate. Over four days\footnote{The PC setup used, dual RTX2080 Ti with 11GB each, could only run the model at 4Hz} the lead ran eleven rounds with about forty sub-agents and checkers, who wrote 66 candidate patches; five checkpoints were promoted, and the final policy carries ten patches. The run used about 22.7M tokens and 1.1K simulated evaluation episodes.

\subsection{Padding noise causes jitter}
\label{sec:pad}
\begin{figure}[t]
\centering
\includegraphics[width=0.9\columnwidth]{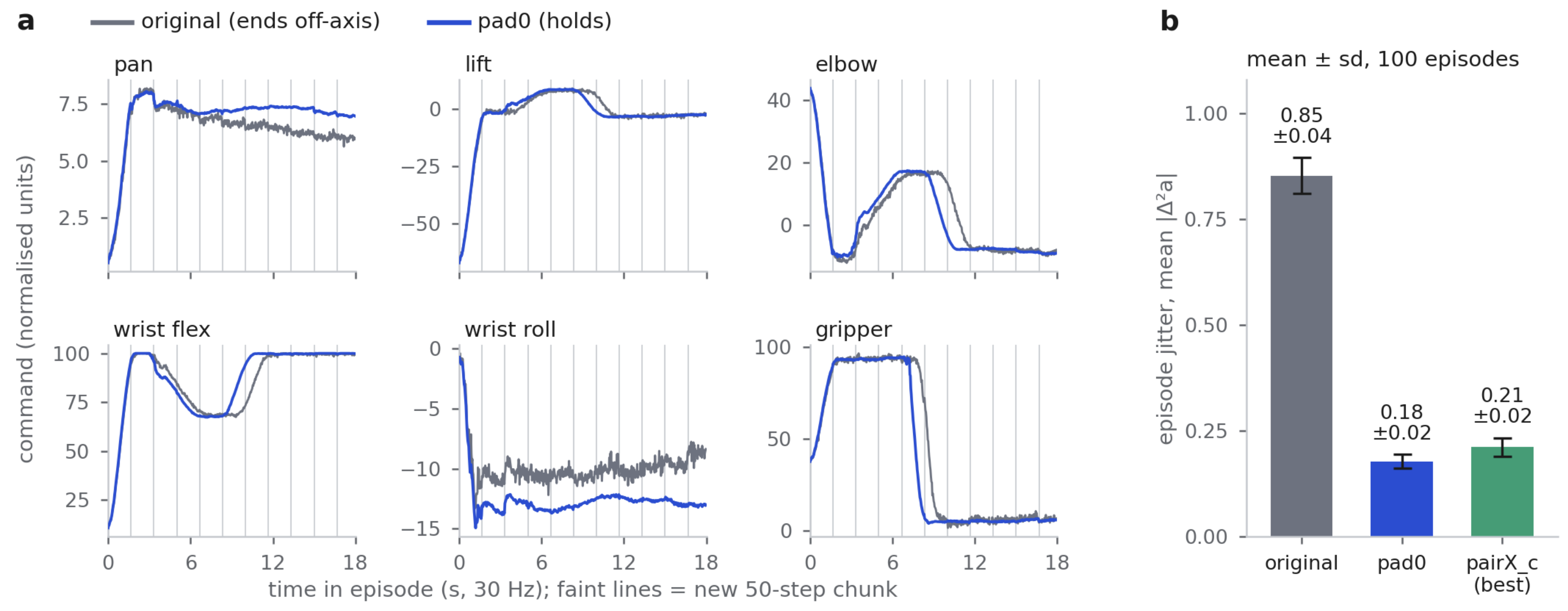}
\caption{Commands (joint position scaled to $[-100, 100]$) for one simulated placement before (gray) and after (blue) the padding patch. Top: the six commanded channels; the original wrist roll oscillates within each 50-step chunk (vertical lines). Bottom: per-step second difference, averaged over channels.}
\label{fig:jitter}
\end{figure}

\begin{figure}[t]
\centering
\includegraphics[width=0.7\columnwidth]{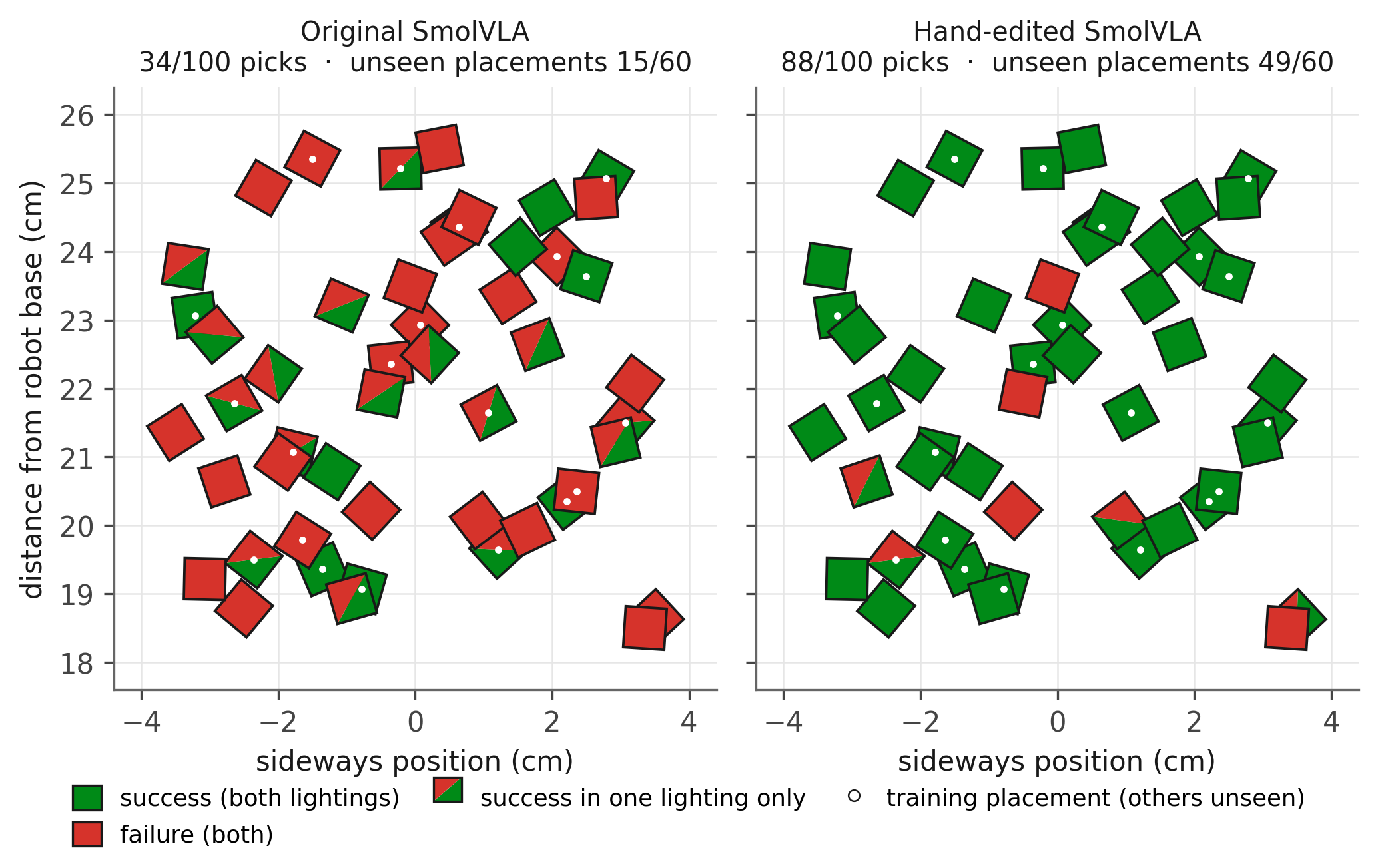}
\caption{Grasp outcomes for original (left) and weight-edited (right) SmolVLA, with success on unseen placements rising from 15/60 to 49/60.}
\label{fig:placements}
\end{figure}
Scanning the weight statistics of every input projection, the lead found that the action input projection treats 6 of its 32 input channels differently from the rest. It read the training code and confirmed that only six channels are supervised: the other 26 start as noise, evolve under an unsupervised velocity, and are read back at every flow step. Its first patch, therefore, zeroed the weights that read them (\texttt{W["action\_in\_proj"][:,6:32]=0}). On stored observations with fixed noise, the patch smoothed every chunk; in closed loop, the wrist oscillation disappeared (Fig.~\ref{fig:jitter}) and held-out success roughly doubled (Table~\ref{tab:results}).

\subsection{Figuring out the Orientation}
\label{sec:facepair}
\begin{figure}[t]
\centering
\includegraphics[width=0.9\columnwidth]{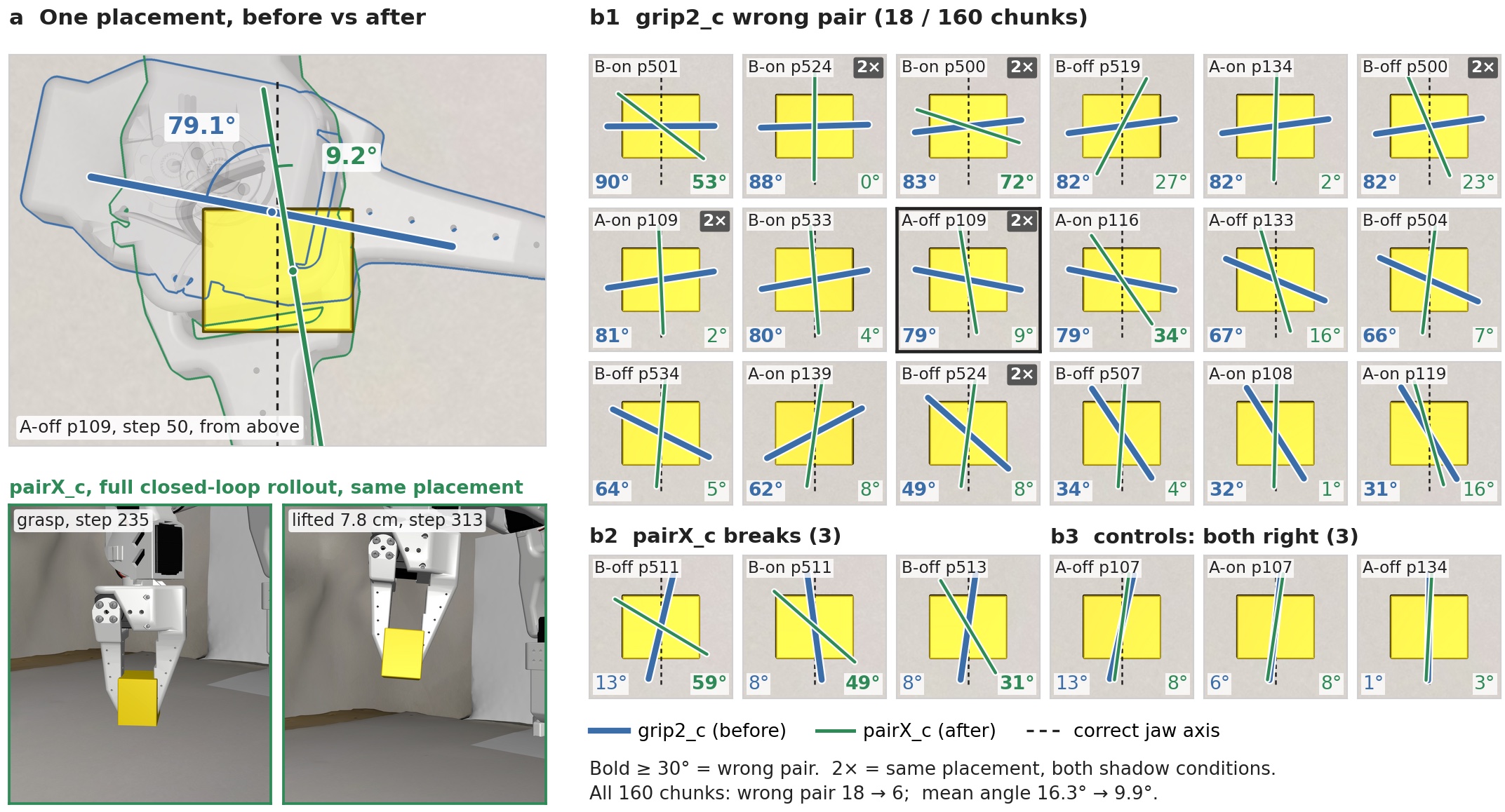}
\caption{Face-pair choice before (blue) and after (green) the agent's last face-pair patch. (a)~One placement from above: the jaw axis moves from 79$^\circ$ to 9$^\circ$ off the correct axis, and the edited policy lifts the block. (b1)~The 18 of 160 first chunks in which the parent chose the wrong face pair; (b2)~chunks the patch broke; (b3)~controls.}
\label{fig:facepair}
\end{figure}
Replaying stored grasps, agents noticed that every success closed across the same pair of faces; the simulator showed that the ``cube'' is a 3.49\,$\times$\,2.86\,cm box whose long side never holds. Linear probes decoded the face pair from intermediate SigLIP layers with 99\% cross-validated accuracy, yet rotating the box by $\pm90^\circ$ moved the first-chunk wrist roll by only a seventh of what was needed: the information was present but barely used. A rank-one rewrite at the vision-language connector fixed two failures but shifted the hand sideways and broke a successful grasp. The retained patch routes a box-side signal from cross-attention heads into a gated wrist-roll correction in four action-expert units; a follow-up patch cut wrong-face first chunks from 18 to 6 of 160 fresh placements (Fig.~\ref{fig:facepair}).

\subsection{Catching Position Overshoots}
\label{sec:checker}
\begin{figure*}[t]
\centering
{\definecolor{acc}{RGB}{200,90,30}\definecolor{fix}{RGB}{40,90,150}\definecolor{gold}{RGB}{222,178,20}%
\begin{tikzpicture}[x=1mm,y=1mm,>={Stealth[length=1.3mm]},
 lab/.style={font=\fontsize{6.2}{7}\selectfont,inner sep=0.5pt},
 ttl/.style={font=\fontsize{7.2}{8}\selectfont,anchor=south west,inner sep=0}]
\def\W{29}\def\P{33}\def\H{25.2}
\definecolor{cLead}{RGB}{47,58,76}\definecolor{cBuild}{RGB}{214,124,36}\definecolor{cCheck}{RGB}{190,58,48}\definecolor{cMain}{RGB}{40,120,74}
\foreach \i/\role/\col/\t in {0/LEAD/cLead/{(a) Hypothesis},1/BUILDER/cBuild/{(b) Edit},2/CHECKER/cCheck/{(c) Unseen test},3/LEAD/cLead/{(d) Rescale},4/MAINLINE/cMain/{(e) Held-out check}}{
  \fill[\col,rounded corners=1mm] (\i*\P,6.2) rectangle (\i*\P+\W,10.4);
  \node[text=white,font=\fontsize{6.4}{7}\selectfont\sffamily\bfseries] at (\i*\P+\W/2,8.3) {\role};
  \node[ttl] at (\i*\P,1) {\t};}
\foreach \i in {0,...,3}{\draw[->,black!45] (\i*\P+\W+0.8,8.3)--(\i*\P+\P-0.8,8.3);}
\foreach \i/\n in {0/{rolling the wrist swings\\the grasp point sideways},1/{edit offsets the arm by\\$1.2\sin\theta$\,cm per chunk},2/{block left on the table:\\the correction overshoots},3/{output scaled by 0.625;\\nothing refit},4/{each square is one held-out\\placement; filled = held}}
  {\node[lab,anchor=north,align=center,text=black!70] at (\i*\P+\W/2,-\H-4.6) {\n};}
\node[anchor=north west,inner sep=0] at (0,0) {\includegraphics[width=\W mm,trim=0.72 46.08 421.2 40.32,clip]{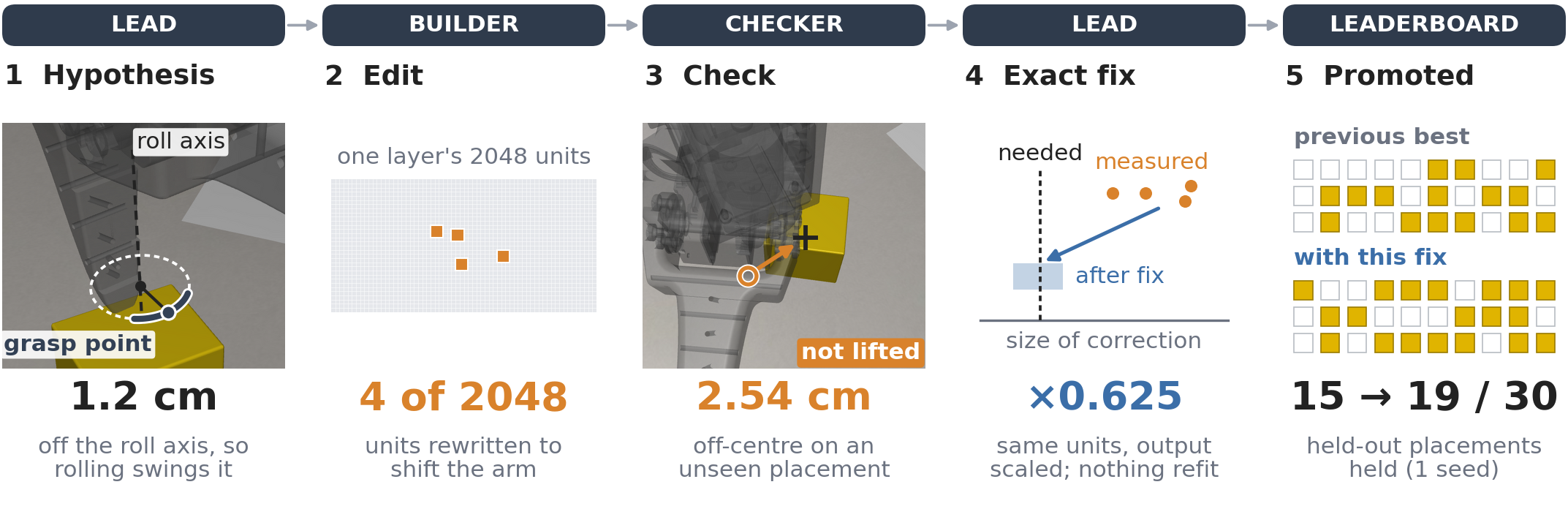}};
\node[anchor=north west,inner sep=0] at (2*\P,0) {\includegraphics[width=\W mm,trim=210.96 46.08 210.96 40.32,clip]{images/align_story_clean.png}};
\begin{scope}[shift={(\P,0)}]
 \draw[black!40] (0,-6) rectangle (\W,-10);
 \foreach \u in {793,862,1193,1311}{\fill[acc] ({\W*(\u/2048)-0.3},-6) rectangle ({\W*(\u/2048)+0.3},-10);}
 \node[lab,anchor=south west,text=black!70] at (0,-5.6) {last-layer MLP, 2048 units};
 \node[lab,anchor=north west,text=acc] at (0,-10.6) {4 units rewritten};
 \draw[->,acc] (\W/2,-14.8)--(\W/2,-18.2);
 \node[lab,anchor=north,align=center,text=black!70] at (\W/2,-18.8) {pan, shoulder, elbow,\\wrist-flex commands};
\end{scope}
\begin{scope}[shift={(3*\P,0)}]
 \def\s{16}
 \draw[black!60] (0,-\H+3)--(\W,-\H+3);
 \foreach \t in {0,0.5,1,1.5}{\draw[black!60] (\t*\s,-\H+3)--(\t*\s,-\H+2.3); \node[lab,text=black!60] at (\t*\s,-\H+1.2) {\t};}
 \node[lab,text=black!60] at (\W/2,-\H-2.4) {correction / full swing};
 \draw[densely dashed] (0.89*\s,-2)--(0.89*\s,-\H+3);
 \fill[black!35] (0,-6.5) rectangle (1.46*\s,-9.5); \node[lab,anchor=south west,fill=white] at (0,-6.3) {as built: 1.46};
 \fill[fix] (0,-14) rectangle (0.91*\s,-17); \node[lab,anchor=south west,text=fix,fill=white] at (0,-13.8) {scaled: 0.91};
 \node[lab,anchor=south west] at (0.89*\s+0.6,-2.6) {needed: 0.89};
\end{scope}
\begin{scope}[shift={(4*\P,0)}]
 \def\q{2.45}
 \node[lab,anchor=north west,text=black!65] at (0,-0.6) {previous best: 15/30};
 \foreach \r/\row in {0/{0,0,0,0,0,1,1,0,0,1},1/{0,1,1,1,0,1,0,1,1,0},2/{0,1,0,0,1,1,1,0,1,1}}{
   \foreach \v [count=\c from 0] in \row{
     \ifnum\v=1 \fill[gold] (\c*\q+0.3,-4.6-\r*\q) rectangle ++(\q-0.6,-\q+0.6);\fi
     \draw[black!35,line width=0.3pt] (\c*\q+0.3,-4.6-\r*\q) rectangle ++(\q-0.6,-\q+0.6);}}
 \node[lab,anchor=north west,text=fix] at (0,-12.8) {with this fix: 19/30};
 \foreach \r/\row in {0/{1,0,0,1,1,1,0,1,1,1},1/{0,1,1,0,0,0,1,1,1,0},2/{0,1,0,1,1,1,1,0,1,1}}{
   \foreach \v [count=\c from 0] in \row{
     \ifnum\v=1 \fill[gold] (\c*\q+0.3,-16.8-\r*\q) rectangle ++(\q-0.6,-\q+0.6);\fi
     \draw[black!35,line width=0.3pt] (\c*\q+0.3,-16.8-\r*\q) rectangle ++(\q-0.6,-\q+0.6);}}
\end{scope}
\end{tikzpicture}}
\caption{How an independent check changed an edit. (a)~The grasp point lies 1.2\,cm off the wrist-roll axis, so correcting the roll moves the hand sideways. (b)~A builder rewrites 4 of the 2048 last-layer units to offset the arm by that amount. (c)~On an unseen placement, a checker finds the block left on the table with the gripper 2.54\,cm off-center: the correction overshoots. (d)~The lead scales the patch's output by 0.625 without refitting, bringing the correction close to what is needed. (e)~Shadow-on held-out placements held before (padding only) and after promotion (one seed).}

\label{fig:checker}
\end{figure*}
Choosing the right face pair more often did not raise success, because the grasp point lies 1.2\,cm off the roll axis: correcting the roll moves the hand sideways by $1.2\sin\theta$\,cm. A builder repurposed four last-layer units to offset the pan, shoulder, elbow, and wrist-flex commands by this amount at each new chunk. The checker confirmed the geometry but found on unseen placements that the correction overshot by about $1.5\times$: the policy keeps 58--86\% of any displacement when it replans, so per-chunk offsets accumulate. The lead rescaled the patch by a fixed factor (Fig.~\ref{fig:checker}).

\subsection{Remaining errors and outcome}
\begin{table}[t]
\centering\footnotesize
\caption{Success of promoted checkpoints (one seed) and mean jitter. On/Off: shadows; --: not evaluated.}
\label{tab:results}
\setlength{\tabcolsep}{2.6pt}
\begin{tabular}{lrrrrrr}
\toprule
 &\multicolumn{3}{c}{Selection}&\multicolumn{2}{c}{Held-out}&\\
\cmidrule(lr){2-4}\cmidrule(lr){5-6}
Checkpoint & On & Off & Fresh & On & Off & Jitter\\
\midrule
Original &9/20&10/20&--&8/30&7/30&0.85\\
Padding &16/20&14/20&--&15/30&14/30&0.18\\
Roll + geometry &19/20&16/20&29/40&19/30&20/30&0.20\\
Position &20/20&19/20&31/40&24/30&25/30&0.22\\
Closing &19/20&19/20&36/40&24/30&25/30&0.23\\
Final &20/20&19/20&36/40&25/30&24/30&0.21\\
\bottomrule
\end{tabular}
\end{table}
For the remaining off-center closes, replays with the true block offset fed back bounded the possible gain and the precision a readout would need. This ruled out a write into the vision encoder before it was built; the promoted patch instead reads the offset from the vision encoder's features of the wrist-camera image, choosing features whose readout changes little when shadows are turned off. A final ``centering close'' derived from the gripper geometry stops the jaw from pushing the block. Held-out success rose from 15/60 to 49/60, and almost all of the jitter reduction came from the padding patch (Table~\ref{tab:results}); the last three checkpoints all reach 49/60.

\subsection{Failure Cases}
We identified two major failure cases in the strategy of using an LLM to edit the weights of a VLA. 

\paragraph{Motions the policy cannot produce} for blocks further outside the trained workspace, no amount of agentic work with our framework was able to reach the desired outcome of a pickup. In our trials, the arm turned too little as it approached the cube, so the gripper closed beside the cube or farther away. In a separate test, we tasked the framework with editing the same VLA to pick up a cup by its handle and found no clear evidence that the edits improved performance on that task at all. Thus, we theorize that weight-programming cannot introduce new behaviors or add radically new observations to the models yet.

\paragraph{Performance trade-offs}
As weight edits accumulated, some metrics that earlier patches had improved began to worsen. For example, \texttt{pairX\_c}, a later descendant of \texttt{pad0}, outperformed \texttt{pad0} on pickup metrics and exhibited higher average jitter (Fig.~\ref{fig:jitter}). Thus, we theorize that, though some behaviors \textit{can} be sharpened, it comes at the cost of slowly deteriorating the overall performance of the model.

\section{Planned Validation}
\label{sec:plan}
We plan on extending the work in Stage 2 through the following:

\textbf{Comparison with post-training baselines.} The central question is how weight-space programming compares with gradient-based adaptation under the same budget. Starting from the same checkpoint, we will compare the agent with full and LoRA fine-tuning \citep{hu2022lora} on additional demonstrations, and with DAgger \citep{ross2011dagger}, which labels the states the policy itself visits with expert actions; in simulation, the scripted demonstrator can provide these labels. All methods receive a matched budget of environment episodes, and we will report success as a function of demonstrations, episodes, and compute.

\textbf{Other architectures.} We will apply the agent to ACT \citep{zhao2023aloha}, BAKU~\cite{haldar2024bakuefficienttransformermultitask}, Diffusion Policy \citep{chi2023diffusion}, etc.

\textbf{Contact-rich and long-horizon tasks.} Block grasping is short and involves little contact. We will add contact-rich tasks, such as peg insertion, and long-horizon tasks, such as opening a drawer and placing an object inside. These test whether a patch stays local when a correction in one phase affects later phases, and they probe the limits identified in Q3.

\textbf{Additional research questions.} For each question below, the answer may be ``no'' or, more likely, ``to an extent''; measuring that extent, and why editing stops working, is itself the contribution.
\begin{itemize}
    \item Sim-to-Real: Can we take a policy trained in simulation and edit it to work on physical hardware? We will train a policy only in simulation, deploy it on a physical SO-101 or UR3e, and let the agent patch it from a small budget of real rollouts. We will compare it with fine-tuning on the same number of real demonstrations, using repeated, randomized trials and a fixed lift-and-hold criterion.
    \item Robot A to robot B: Can the agent adapt a policy trained for one robot to another? We will transfer policies from an SO-101 to a UR3e and to intermediate variants of the SO-101 whose link lengths, joint limits, and camera mounts differ by controlled amounts, and measure how the agent's success and editing effort scale as this gap grows.
    \item Transfer across models: After the agent has repaired SmolVLA on a robot and task, does its experiment log and model map help it edit a different architecture, such as a $\pi_0$-family model \citep{black2024pi0}, on the same robot and task? We will compare the episodes and patches needed with and without the SmolVLA memory, and record which lessons transfer and which failure types are new.
    \item Unlearning: Can the agent remove one skill from a multi-task policy without affecting the others? We will measure success on the removed task and on the retained tasks, and test whether the removed skill returns after brief fine-tuning.
\end{itemize}

\section{Conclusion}
An LLM agent programmed a VLA's weights, inferring every effect from closed-loop trajectories. It repaired three grasping failures in simulation, and possibly a calibration gap on hardware, but failed when the needed behavior lay outside the policy's demonstrated action distribution. We plan to test whether this repair--acquisition boundary holds.

\clearpage
\bibliographystyle{plainnat}
\bibliography{references}

@article{shukor2025smolvla, author={Shukor, Mustafa and Aubakirova, Dana and Capuano, Francesco and Kooijmans, Pepijn and Palma, Steven and Zouitine, Adil and Aractingi, Michel and Pascal, Caroline and Russi, Martino and Marafioti, Andres and Alibert, Simon and Cord, Matthieu and Wolf, Thomas and Cadene, Remi}, title={\href{https://arxiv.org/abs/2506.01844}{SmolVLA: A Vision-Language-Action Model for Affordable and Efficient Robotics}}, journal={arXiv preprint arXiv:2506.01844}, year={2025}}

@article{kim2024openvla, author={Kim, Moo Jin and Pertsch, Karl and Karamcheti, Siddharth and Xiao, Ted and Balakrishna, Ashwin and Nair, Suraj and others}, title={\href{https://arxiv.org/abs/2406.09246}{OpenVLA: An Open-Source Vision-Language-Action Model}}, journal={arXiv preprint arXiv:2406.09246}, year={2024}}

@article{black2024pi0, author={Black, Kevin and Brown, Noah and Driess, Danny and Esmail, Adnan and Equi, Michael and Finn, Chelsea and others}, title={\href{https://arxiv.org/abs/2410.24164}{$\pi_0$: A Vision-Language-Action Flow Model for General Robot Control}}, journal={arXiv preprint arXiv:2410.24164}, year={2024}}

@article{lu2024aiscientist, author={Lu, Chris and Lu, Cong and Lange, Robert Tjarko and Foerster, Jakob and Clune, Jeff and Ha, David}, title={\href{https://arxiv.org/abs/2408.06292}{The {AI} Scientist: Towards Fully Automated Open-Ended Scientific Discovery}}, journal={arXiv preprint arXiv:2408.06292}, year={2024}}

@inproceedings{hu2022lora, author={Hu, Edward J. and Shen, Yelong and Wallis, Phillip and Allen-Zhu, Zeyuan and Li, Yuanzhi and Wang, Shean and Wang, Lu and Chen, Weizhu}, title={\href{https://arxiv.org/abs/2106.09685}{LoRA: Low-Rank Adaptation of Large Language Models}}, booktitle={International Conference on Learning Representations}, year={2022}}

@inproceedings{meng2022rome, author={Meng, Kevin and Bau, David and Andonian, Alex and Belinkov, Yonatan}, title={\href{https://arxiv.org/abs/2202.05262}{Locating and Editing Factual Associations in GPT}}, booktitle={Advances in Neural Information Processing Systems}, volume={35}, year={2022}}

@inproceedings{haon2025steering, author={H\"aon, Bear and Stocking, Kaylene Caswell and Chuang, Ian and Tomlin, Claire}, title={\href{https://proceedings.mlr.press/v305/haon25a.html}{Mechanistic Interpretability for Steering Vision Language Action Models}}, booktitle={Conference on Robot Learning}, series={Proceedings of Machine Learning Research}, volume={305}, pages={2743--2762}, year={2025}}

@inproceedings{lipman2023flow, author={Lipman, Yaron and Chen, Ricky T. Q. and Ben-Hamu, Heli and Nickel, Maximilian and Le, Matt}, title={\href{https://arxiv.org/abs/2210.02747}{Flow Matching for Generative Modeling}}, booktitle={International Conference on Learning Representations}, year={2023}}

@misc{takehi2026weightspace,
  title        = {{Sparks of Weight-Space Programming: LLMs can natively read \& write neural network weights}},
  author       = {Takehi, Rikiya and Teoh, Jayden and Zhang, Alex and Khattab, Omar},
  year         = {2026},
  month        = nov,
  howpublished = {\url{https://rikiyat.github.io/blog/weight-space-programming/}},
  note         = {Blog post}
}

@inproceedings{pumacay2024colosseum, author={Pumacay, Wilbert and Singh, Ishika and Duan, Jiafei and Krishna, Ranjay and Thomason, Jesse and Fox, Dieter}, title={\href{https://arxiv.org/abs/2402.08191}{THE COLOSSEUM: A Benchmark for Evaluating Generalization for Robotic Manipulation}}, booktitle={Robotics: Science and Systems}, year={2024}}

@inproceedings{brohan2023rt2, author={Brohan, Anthony and Brown, Noah and Carbajal, Justice and Chebotar, Yevgen and Chen, Xi and Choromanski, Krzysztof and others}, title={\href{https://arxiv.org/abs/2307.15818}{RT-2: Vision-Language-Action Models Transfer Web Knowledge to Robotic Control}}, booktitle={Conference on Robot Learning}, year={2023}}

@inproceedings{kim2025oft, author={Kim, Moo Jin and Finn, Chelsea and Liang, Percy}, title={\href{https://arxiv.org/abs/2502.19645}{Fine-Tuning Vision-Language-Action Models: Optimizing Speed and Success}}, booktitle={Robotics: Science and Systems}, year={2025}}

@inproceedings{chi2023diffusion, author={Chi, Cheng and Xu, Zhenjia and Feng, Siyuan and Cousineau, Eric and Du, Yilun and Burchfiel, Benjamin and others}, title={\href{https://arxiv.org/abs/2303.04137}{Diffusion Policy: Visuomotor Policy Learning via Action Diffusion}}, booktitle={Robotics: Science and Systems}, year={2023}}

@inproceedings{zhao2023aloha, author={Zhao, Tony Z. and Kumar, Vikash and Levine, Sergey and Finn, Chelsea}, title={\href{https://arxiv.org/abs/2304.13705}{Learning Fine-Grained Bimanual Manipulation with Low-Cost Hardware}}, booktitle={Robotics: Science and Systems}, year={2023}}

@article{alain2016probes, author={Alain, Guillaume and Bengio, Yoshua}, title={\href{https://arxiv.org/abs/1610.01644}{Understanding intermediate layers using linear classifier probes}}, journal={arXiv preprint arXiv:1610.01644}, year={2016}}

@inproceedings{hewitt2019control, author={Hewitt, John and Liang, Percy}, title={\href{https://arxiv.org/abs/1909.03368}{Designing and Interpreting Probes with Control Tasks}}, booktitle={Conference on Empirical Methods in Natural Language Processing}, year={2019}}

@inproceedings{geiger2021causal, author={Geiger, Atticus and Lu, Hanson and Icard, Thomas and Potts, Christopher}, title={\href{https://arxiv.org/abs/2106.02997}{Causal Abstractions of Neural Networks}}, booktitle={Advances in Neural Information Processing Systems}, year={2021}}

@article{novikov2025alphaevolve, author={Novikov, Alexander and Vu, Ngan and Eisenberger, Marvin and Dupont, Emilien and Huang, Po-Sen and Wagner, Adam Zsolt and others}, title={\href{https://arxiv.org/abs/2506.13131}{AlphaEvolve: A coding agent for scientific and algorithmic discovery}}, journal={arXiv preprint arXiv:2506.13131}, year={2025}}

@article{zhang2025dgm, author={Zhang, Jenny and Hu, Shengran and Lu, Cong and Lange, Robert and Clune, Jeff}, title={\href{https://arxiv.org/abs/2505.22954}{Darwin G\"odel Machine: Open-Ended Evolution of Self-Improving Agents}}, journal={arXiv preprint arXiv:2505.22954}, year={2025}}

@inproceedings{zhai2023siglip, author={Zhai, Xiaohua and Mustafa, Basil and Kolesnikov, Alexander and Beyer, Lucas}, title={\href{https://arxiv.org/abs/2303.15343}{Sigmoid Loss for Language Image Pre-Training}}, booktitle={IEEE/CVF International Conference on Computer Vision}, year={2023}}

@inproceedings{todorov2012mujoco, author={Todorov, Emanuel and Erez, Tom and Tassa, Yuval}, title={\href{https://doi.org/10.1109/IROS.2012.6386109}{{MuJoCo}: A Physics Engine for Model-Based Control}}, booktitle={IEEE/RSJ International Conference on Intelligent Robots and Systems}, pages={5026--5033}, year={2012}}

@misc{karpathy2026autoresearch, author={Karpathy, Andrej}, title={autoresearch: {AI} Agents Running Research on Single-{GPU} nanochat Training Automatically}, howpublished={\url{https://github.com/karpathy/autoresearch}}, year={2026}, note={GitHub repository}}

@article{ahmed2026mind, author={Ahmed, Riad and Nag, Sujosh and Akash, Moniruzzaman and Begum, Momotaz}, title={\href{https://arxiv.org/abs/2611.10400}{Detecting and Explaining Robot Policy Failures from Sparse Internal Features}}, journal={arXiv preprint arXiv:2611.10400}, year={2026}}

@inproceedings{ross2011dagger, author={Ross, St\'ephane and Gordon, Geoffrey J. and Bagnell, J. Andrew}, title={\href{https://arxiv.org/abs/1011.0686}{A Reduction of Imitation Learning and Structured Prediction to No-Regret Online Learning}}, booktitle={International Conference on Artificial Intelligence and Statistics}, year={2011}}

@misc{haldar2024bakuefficienttransformermultitask,
      title={BAKU: An Efficient Transformer for Multi-Task Policy Learning}, 
      author={Siddhant Haldar and Zhuoran Peng and Lerrel Pinto},
      year={2024},
      eprint={2406.07539},
      archivePrefix={arXiv},
      primaryClass={cs.RO},
      url={https://arxiv.org/abs/2406.07539}, 
}
\end{document}